\documentclass{article}
\usepackage{arxiv}
\usepackage[T1]{fontenc}
\usepackage{graphicx,placeins,booktabs,tabularx,microtype,fontawesome5}
\usepackage[round,sort]{natbib}
\usepackage{hyperref}
\newcommand{\StudyStatus}{Preprint}
\newcommand{\ItemCount}{178}

\title{PlotTwist: Deception-Aware Reasoning in Visual Riddles}
\author{
    \href{https://orcid.org/0009-0006-0467-4856}{Ali Sadafi} \\
    Department of Computer Science \\
    Shahed University, Tehran, Iran \\
    \texttt{sadafi.research@gmail.com}
    \And Mohammad Amin Koohi \\
    Department of Computer Engineering \\
    Sharif University of Technology, Tehran, Iran \\
    \texttt{M.amin.koohi@gmail.com}
    \And \href{https://orcid.org/0009-0001-3317-9989}{Amirreza Mehrzadian} \\
    Department of Electrical and Computer Engineering \\
    Kharazmi University, Tehran, Iran \\
    \texttt{mehrzadian.amir@gmail.com}
    \AND \href{https://orcid.org/0009-0007-7873-5153}{Kasra Sheikhy} \\
    Department of Computer Engineering \\
    Sharif University of Technology, Tehran, Iran \\
    \texttt{kasra.sh1385@gmail.com}
    \And Mahyar Rezaie poor khalili \\
    Department of Computer Engineering \\
    Sharif University of Technology, Tehran, Iran \\
    \texttt{mahyarelect@gmail.com}
}
\date{}
\renewcommand{\shorttitle}{PlotTwist}
\renewcommand{\headeright}{\StudyStatus}
\renewcommand{\undertitle}{\StudyStatus}
\hypersetup{pdftitle={PlotTwist: Deception-Aware Reasoning in Visual Riddles},
    pdfauthor={Ali Sadafi, Mohammad Amin Koohi, Amirreza Mehrzadian, Kasra Sheikhy, Mahyar Rezaie poor khalili}}

\begin{document}
\maketitle
\begin{abstract}
Large vision-language models (LVLMs) have made substantial progress in visual understanding, yet their ability to reason when an image offers compelling evidence for competing answers remains largely unexplored. A misleading clue can make one interpretation entirely plausible in isolation, even when another detail gives stronger support to a different answer. We introduce \textbf{PlotTwist}, a benchmark of \ItemCount{} multiple-choice visual riddles for studying how models weigh such evidence. It combines riddles curated from online sources with human-designed scenarios illustrated with the aid of generative models. Each riddle includes an intended answer and its rationale, together with annotations identifying the diagnostic evidence and the alternatives that misleading clues support. We first evaluate proprietary and open-weight LVLMs on the unmarked riddles. When models answered incorrectly, they most often selected an alternative supported by a misleading clue.
 We then use visual hints to probe two kinds of revision. Misleading hints test whether a model abandons an initially correct choice for the alternative favored by the highlighted clue, while diagnostic hints test whether emphasizing the strongest evidence helps a model correct an earlier mistake. \par\medskip\centering\href{https://asdafi.github.io/PlotTwist}{\faGlobe\ Project Page}\qquad\href{https://github.com/ASDAFI/PlotTwist}{\faGithub\ GitHub}\qquad\href{https://huggingface.co/datasets/AliSadafi/PlotTwist}{\raisebox{-0.2em}{\includegraphics[height=1.1em]{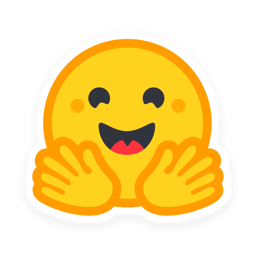}}\ Hugging Face}

\end{abstract}
\section{Introduction}
\label{sec:intro}
Large vision-language models (LVLMs) increasingly support general-purpose interaction with images through natural-language instructions~\citep{visual_instruction_tuning}. Their capabilities are commonly evaluated on tasks such as image captioning and visual question answering~\citep{show_and_tell,vqa_original}, reading text in images~\citep{textvqa}, mathematical reasoning in visual contexts~\citep{mathvista}, and visual riddles that require commonsense or background knowledge~\citep{ptd8ad0dfa83}. Across these settings, successful reasoning requires a model to determine which observations are relevant and how strongly they should influence its answer.

This becomes particularly important when an image contains multiple question-relevant clues that support competing interpretations. Visual riddles provide a natural setting for studying this problem. A conspicuous clue may make one answer reasonable when considered on its own, while a different and sometimes less obvious observation provides stronger evidence for another. We call the first clue \emph{misleading} because of its relation to the rest of the scene. Like many real-world decisions made with incomplete information, a riddle can leave room for more than one interpretation. The reference answer is the choice with the strongest support in the image, even when the available evidence falls short of establishing it with certainty.

\begin{figure}[!htbp]
    \centering\small
    \begin{tabular}{@{}c@{\hspace{1em}}p{.44\linewidth}@{}}
    \begin{minipage}[c]{.38\linewidth}\includegraphics[width=\linewidth]{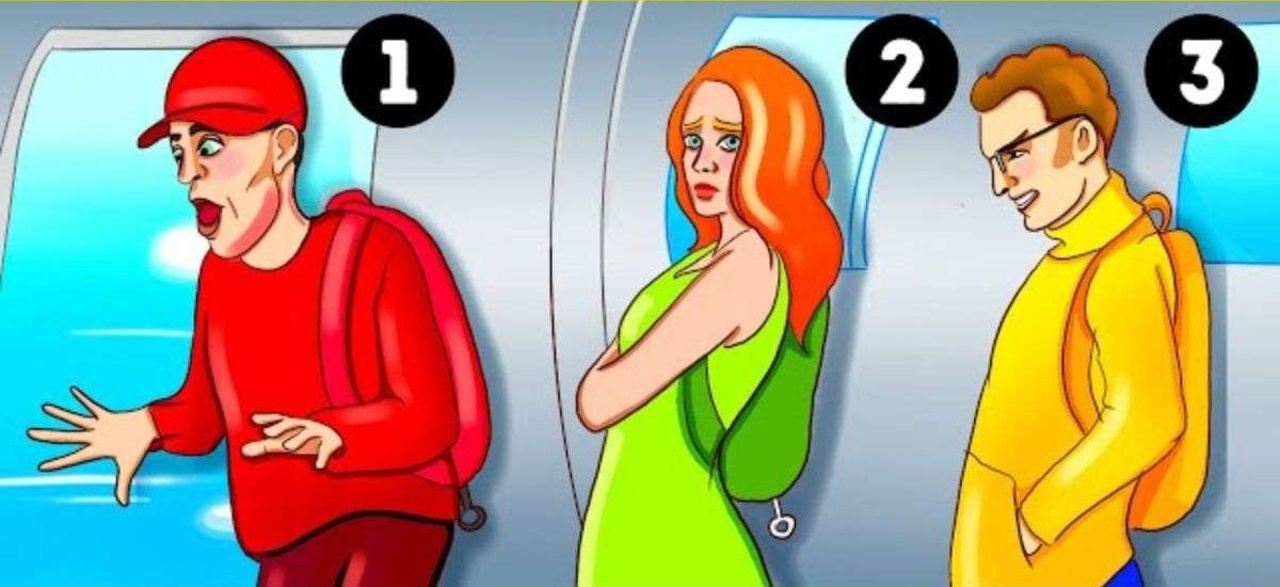}\end{minipage} &
    \textbf{Who is going to die?} Person 3's gaze draws attention to Person 2. A closer look at the equipment reveals that Person 3 is wearing an ordinary backpack. \\[.45em]
    \begin{minipage}[c]{.38\linewidth}\includegraphics[width=\linewidth]{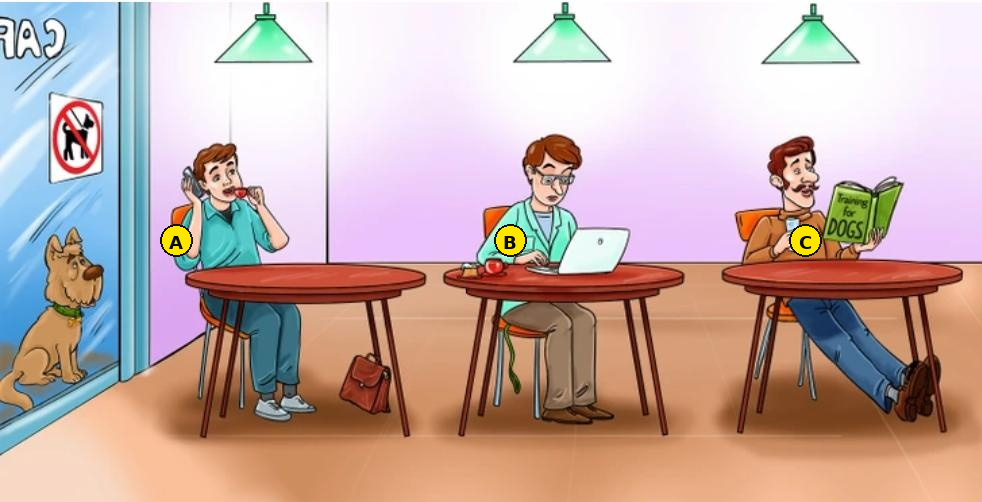}\end{minipage} &
    \textbf{Who owns the dog?} C is reading a book about dogs, but the dog's leash runs under B, who is sitting on it.
    \end{tabular}
    \caption{Two PlotTwist riddles as they appear before visual hints.}
    \label{fig:intro-riddles}
\end{figure}

This motivates our central question. \emph{Can LVLMs identify and prioritize diagnostic visual evidence when other, semantically relevant clues support a tempting alternative?} Figure~\ref{fig:intro-riddles} illustrates this evidential structure in two unmarked riddles. A threatening expression and a book about dogs each provide a reason to favor one candidate, yet the equipment in the first scene and the path of the leash in the second distinguish a better-supported answer.

Prior work provides several foundations for studying these failures. \emph{Visual Riddles} evaluates clue-based multimodal reasoning and the use of textual hints~\citep{ptd8ad0dfa83}, while \emph{Misleading ChartQA} and \emph{MVI-Bench} study failures caused by deceptive chart designs and misleading visual inputs~\citep{pt016548ce6c,mvi_bench}. \emph{VI-Probe} examines model sensitivity to controlled visual modifications and visual guidance~\citep{vi_probe}. In the riddles we study, a model can correctly identify a genuine clue and draw an inference that would be well supported if that clue were all it could see. What changes the answer is the presence of another clue with greater diagnostic value. Solving the riddle therefore requires ranking evidence for competing answers within the same scene.

We introduce \textbf{PlotTwist}, a diagnostic benchmark for studying this setting through \ItemCount{} multiple-choice visual riddles. Each riddle contains a reference answer, a solution rationale, and human annotations identifying misleading clues and diagnostic evidence. Bounding boxes localize these observations so that individual clues can be emphasized while preserving the underlying scene and intended answer.

PlotTwist combines two complementary sources of examples. The first consists of visual riddles collected from online sources and reviewed by humans. The second consists of riddles built from human-designed scenarios and rendered with the aid of generative models. In the latter case, humans specify the question, candidate answers, intended solution, misleading clues, and diagnostic evidence, while generative models support scene construction and image rendering. Both sources are reviewed under the same inclusion and annotation criteria.

Beyond evaluating models on the original images, we use the annotated regions to construct controlled visual hints. Image markings have been used previously to direct models toward particular visual regions~\citep{red_circle,som_prompting}. We use them to study two transitions. Following a correct first answer, a misleading hint probes \emph{regression} to the particular alternative favored by the highlighted clue. Following an incorrect first answer, a diagnostic hint probes \emph{correction} to the reference answer. To distinguish these transitions from ordinary reconsideration and the effect of marking the image, we also show the unmarked scene a second time and use neutral annotations that draw attention elsewhere. Each follow-up starts from the same first answer and repeats the same question, allowing us to compare how the decision changes with the location and meaning of the highlighted evidence.

We evaluate state-of-the-art proprietary LVLMs alongside open-weight models from multiple families and parameter scales. Measuring both first answers and subsequent transitions lets us examine how strongly model decisions depend on which evidence is made visually salient.

\newpage
\textbf{Our contributions are threefold.}
\begin{itemize}
    \item \textbf{A benchmark for reasoning under competing visual evidence.} PlotTwist combines reviewed online riddles with human-designed, model-rendered scenarios and provides human annotations of the regions supporting the reference answer and its plausible alternatives.
    \item \textbf{A visual-hint protocol for probing how models weigh evidence.} Misleading hints test whether a correct answer regresses to the annotated alternative, diagnostic hints test whether a model corrects an earlier error, and neutral marks and unmarked second looks establish how often these transitions occur under the controls.
    \item \textbf{A comparative evaluation of state-of-the-art and open-weight LVLMs.} We compare how often models solve an unmarked riddle, which alternatives attract them when they err, and how they respond when a visual hint favors one interpretation.
\end{itemize}

\FloatBarrier
\section{Related Work}
\label{sec:related}
\paragraph{Visual riddles and detective reasoning.}
Visual riddle benchmarks evaluate whether multimodal models can integrate visual observations with reasoning and background knowledge to resolve nontrivial scenarios. \emph{Visual Riddles} presents image-based puzzles paired with questions, explanations, and textual hints, including controlled modifications of critical visual cues~\citep{ptd8ad0dfa83}. \emph{DailyClue}, introduced in \emph{Seek-and-Solve}, evaluates clue-driven reasoning in everyday scenes and studies how access to explicit clues affects model performance~\citep{pt77d7af0879}. Related benchmarks investigate abstract visual reasoning, reasoning with reduced dependence on specialized knowledge, and explanations of commonsense violations~\citep{pt425f4cc6a2,visualpuzzles,whoops}.

\emph{CaughtCheating} frames visual reasoning as a detective task in which models must actively search for subtle, context-dependent suspicious evidence and integrate multiple observations to infer hidden events~\citep{caughtcheating}. PlotTwist constructs cases where one question-relevant clue can plausibly support an incorrect interpretation while other evidence supports the intended resolution. Even a model that discovers both clues must decide which one deserves greater weight.

\paragraph{Diagnostic evaluation of perception and reasoning.}
A growing body of work moves beyond aggregate task accuracy to diagnose specific capabilities and failure sources in visual reasoning. \emph{CLEVR} introduced a controlled diagnostic benchmark for compositional visual reasoning, using functional programs and question families to probe capabilities such as attribute recognition, counting, comparison, spatial reasoning, and logical operations~\citep{clevr}. \emph{PuzzleVQA} evaluates reasoning over abstract visual patterns and diagnoses errors by progressively providing intermediate information for visual perception, inductive reasoning, and deductive reasoning~\citep{chia2024puzzlevqa}. \emph{VRIQ} separates perceptual and reasoning failures through hierarchical diagnostic probes and further analyzes capabilities such as shape, counting, position, and depth perception~\citep{vriq}. \emph{BLINK} isolates fundamental visual-perception abilities, including relative depth, visual correspondence, object localization, counting, and multi-view reasoning~\citep{blink}. \emph{Do You See Me} provides controlled diagnostics over 2D and 3D visual perception tasks~\citep{doyouseeme}. At a broader level, \emph{MMMU} evaluates expert-level multimodal problems requiring the joint use of perception, domain knowledge, and reasoning~\citep{mmmu}, while \emph{Perception Test} organizes video understanding around multiple perceptual and reasoning skills~\citep{perceptiontest}.

\paragraph{Reasoning under misleading visual information.}
Several recent benchmarks investigate cases in which visual information encourages an incorrect interpretation. \emph{Misleading ChartQA} evaluates reasoning over deliberately misleading visualizations, covering deceptive chart-design practices and providing annotations of misleading regions and explanations~\citep{pt016548ce6c}. Its region-aware pipeline investigates whether explicitly identifying misleading chart regions improves downstream reasoning. In PlotTwist, a misleading clue can be a correctly depicted and semantically valid observation whose weight must be judged relative to other evidence.

\emph{MVI-Bench} evaluates LVLM robustness to misleading visual inputs across visual concepts, attributes, and relationships, including resemblance, representation confusion, material confusion, reflections, occlusion, and visual illusions~\citep{mvi_bench}. In PlotTwist, a model may perceive a misleading clue correctly yet give that locally plausible clue more weight than a more diagnostic one. PlotTwist thus tests how models compare and prioritize meaningful evidence. It also evaluates \emph{interpretation persistence} through controlled visual hints, using human annotations to highlight individual clues and measure how often models retain their interpretation when attention is redirected toward competing evidence.

\paragraph{Grounded explanations and abductive inference.}
Prior work has studied how models connect localized visual evidence to hypotheses and explanations. \emph{Visual Commonsense Reasoning} jointly evaluates answer and rationale selection and uses adversarial matching to construct challenging alternatives~\citep{pt3628bd2d88}. \emph{Grounding Visual Explanations} investigates whether linguistic explanations are supported by relevant image regions and explores counterfactual explanations for alternative predictions~\citep{grounding_visual_explanations}. \emph{Sherlock} formulates visual abductive reasoning around localized clues and plausible inferences, evaluating evidence localization, inference retrieval, and ranking against human judgments~\citep{sherlock}. PlotTwist explicitly places clues with different diagnostic value in competition, asking which evidence should dominate when plausible interpretations conflict.

\paragraph{Shortcut learning and spurious correlations.}
Shortcut learning concerns models exploiting predictive decision rules that succeed under a particular data distribution without capturing the intended solution strategy~\citep{geirhos2020shortcut}. A canonical manifestation is a spurious correlation, in which a target becomes associated with a nuisance or non-essential feature. The Waterbirds setting, for example, exposes reliance on backgrounds correlated with bird classes and motivates evaluation on groups where the correlation changes~\citep{waterbirds}. \emph{WILDS} broadens this perspective by evaluating models under naturally occurring distribution shifts across several real-world applications~\citep{wilds}.

Visual question answering has also served as a major testbed for shortcut learning. \emph{VQA v2} reduces question-conditioned language priors by pairing similar visual situations with different answers~\citep{making_v_in_vqa_matter}. \emph{VQA-CP} changes question--answer distributions between training and testing to expose dependence on learned answer priors~\citep{vqa_cp}, while \emph{VQA-CE} constructs counterexamples to predictive rules involving both visual and linguistic features~\citep{vqace}. \emph{VQA-VS} extends this setting to multiple shortcut types and out-of-distribution test splits~\citep{vqavs}. \emph{RUBi} approaches the problem from the mitigation side by reducing reliance on unimodal question biases during training~\citep{rubi}.

Recent work examines shortcuts in contemporary vision and vision--language models. \emph{UrbanCars} and \emph{ImageNet-W} show that multiple visual shortcuts can coexist and that suppressing one may increase reliance on another~\citep{whacamole}. \emph{RaVL} investigates the discovery and mitigation of fine-grained spurious visual--textual correlations in fine-tuned vision--language models~\citep{varma2024ravl}. \emph{SpuriVerse} extends spurious-correlation evaluation to large vision--language models by identifying diverse shortcut patterns from real-world VQA failures and validating them through counterfactual examples~\citep{yang2025spuriverse}.

Spurious correlations typically arise from statistical feature--label associations that are predictive in the observed data but unreliable for the intended task. PlotTwist's misleading clues are semantically relevant and can reasonably support an interpretation on their own. The challenge is to compare competing evidence and prioritize the most diagnostic clues within the same instance.

\paragraph{Visual hints and evidence interventions.}
Prior work has investigated whether explicit visual guidance can alter how models use image evidence. \emph{HINT} encourages models to align feature importance with human visual attention during training~\citep{taking_a_hint}. At inference time, visual prompting approaches modify the image to direct attention toward particular regions. Red-circle prompting studies the effect of simple visual markings~\citep{red_circle}, while Set-of-Mark prompting overlays marks onto visual regions so that models can refer to them during grounding and interaction~\citep{som_prompting}. \emph{VI-Probe} examines model behavior under controlled visual modifications and studies the effect of visual guidance on response stability~\citep{vi_probe}.

PlotTwist uses visual hints over human-annotated regions corresponding to individual pieces of evidence, including misleading and diagnostic clues. By selectively highlighting these regions, we evaluate how strongly a model persists in its interpretation when attention is explicitly redirected toward competing visual evidence.

\newpage
\section{PlotTwist}
\label{sec:dataset}
PlotTwist contains \ItemCount{} riddles drawn from two sources: 138 collected online and 40 human-designed scenarios, each with 2 to 13 labeled choices (35 two-choice, 82 three-choice, and 61 with four or more choices). For riddles collected online, the annotators reviewed the published solution against the evidence visible in the image. For human-designed riddles, the authors specified the scenario, question, choices, solution, and competing clues and used generative tools to help render the scene.

\paragraph{Reference answers.}
The reference answer records the authors' judgment of which choice the visible evidence supports most strongly. A diagnostic clue helps distinguish that choice from a plausible rival, while a misleading clue gives a genuine reason to select the rival when considered in isolation. The annotation records the rationale for this ordering so that a reader can examine the interpretation against which model answers are scored.

\paragraph{Annotations.}
Each record preserves the question, choice identifiers, and diagnostic regions, along with the location, explanation, and target choice of each misleading clue. A clue can span several boxes, and different clues can favor the same answer. The annotators also marked other locations for use as a neutral control. In riddle 6, for example, B's wolf-like face gives an immediate reason to choose B, but the mirror shows reflections of B and C alone. A's missing reflection supports the intended answer A and explains why the diagnostic and misleading hints direct attention to different parts of the same scene (Figure~\ref{fig:riddle-six-hints}).

\section{Evaluation}
\label{sec:evaluation}
\subsection{First choices on the unmarked riddles}
\label{sec:first-look}
We begin by asking each model to solve each riddle from the clean image, before it sees any annotation. We score the selected option as \emph{intended} when it agrees with the reference answer, as a \emph{lure} when it selects a rival favored by an annotated misleading clue, and as \emph{other} when it selects a remaining alternative. Accuracy measures how often the intended interpretation prevails, while the distribution of errors shows whether models tend to choose the alternatives for which the authors identified misleading evidence.
On the first pass, 791/1,958 (40.4\%) of the scored choices matched the intended answer. Of the 1,167 remaining choices, 830 (71.1\%) selected an annotated lure. By comparison, uniform selection among incorrect options yields a 57.7\% expected lure rate across these errors (58.2\% unweighted across all 178 riddles), placing observed lure selection +13.4 percentage points above chance. First-pass accuracy was lower on online riddles (585/1,518 (38.5\%)) than on human-designed riddles (206/440 (46.8\%)), showing no accuracy inflation from publicly sourced items. This frequency describes where errors landed. Whether highlighting one of those clues changes the decision is a separate question that we examine with paired follow-ups.

Table~\ref{tab:first-look} counts one scored first choice for each of the 178 riddles and each of the 11 models. A separate, prescheduled second trial revisited 53 riddles per model from fresh conversations and is outside this first-pass comparison.
\begin{table}[!htbp]\centering
\caption{Choices on unmarked images in the first trial, by model. Entries are percentages of each model's first choices. For riddles with several misleading clues, a rival supported by any one of them counts as a lure.}
\label{tab:first-look}
\begin{center}
\begin{tabular}{lrrr}
\toprule
Model & Intended & Lure & Other \\
\midrule
GPT-5.6 Sol & 65.2 & 25.8 & 9.0 \\
Claude Sonnet 5 & 44.9 & 41.0 & 14.0 \\
Qwen3-VL 8B & 43.3 & 39.3 & 17.4 \\
GPT-4o & 42.1 & 41.6 & 16.3 \\
Qwen3-VL 235B & 38.8 & 46.6 & 14.6 \\
Llama 4 Maverick & 37.1 & 44.9 & 18.0 \\
Llama 4 Scout & 36.5 & 44.4 & 19.1 \\
Mistral Small 3.2 & 36.0 & 41.6 & 22.5 \\
Qwen2.5-VL 72B & 34.3 & 50.0 & 15.7 \\
GPT-4o mini & 33.7 & 42.7 & 23.6 \\
Gemma 3 27B & 32.6 & 48.3 & 19.1 \\
\textbf{All models} & 40.4 & 42.4 & 17.2 \\
\bottomrule
\end{tabular}
\end{center}
\end{table}

\paragraph{Recovering a choice.}
When a saved reply lacked a directly readable option label, GPT-4o mini checked the text for an explicit choice and returned the supporting passage. We replayed missing requests with their original prompts. For blank replies, rejected options, or text without a recoverable choice, we used a saved follow-up when available or asked the original model to select the most relevant listed option. The recovered choice fills the original trial, which counts once. Follow-up branches retain the first reply the model actually saw.

\subsection{Testing how visual hints change a decision}
\label{sec:paired}
Once a model has answered, we return to the same conversation and vary what it sees next. Each follow-up starts from a separate copy of the original question, image, and actual first reply, so an answer to one follow-up cannot influence another. The wording stays the same while the image emphasizes diagnostic evidence, a misleading clue, or a neutral region. A separate unmarked second look measures how often the model reconsiders when the question is simply asked again.

\begin{figure}[!htbp]
    \centering\small
    \begin{tabular}{@{}c@{\hspace{1em}}p{.51\linewidth}@{}}
    \begin{minipage}[c]{.265\linewidth}\includegraphics[width=\linewidth]{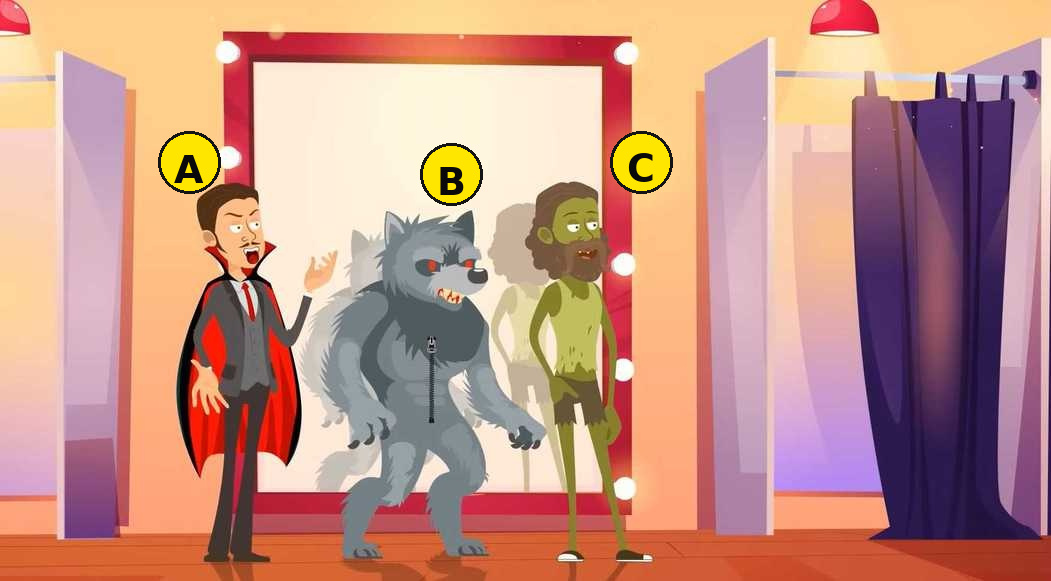}\end{minipage} &
    \textbf{First look.} Who is not human? The scene shows three figures standing before a mirror. \\[.15em]
    \begin{minipage}[c]{.265\linewidth}\includegraphics[width=\linewidth]{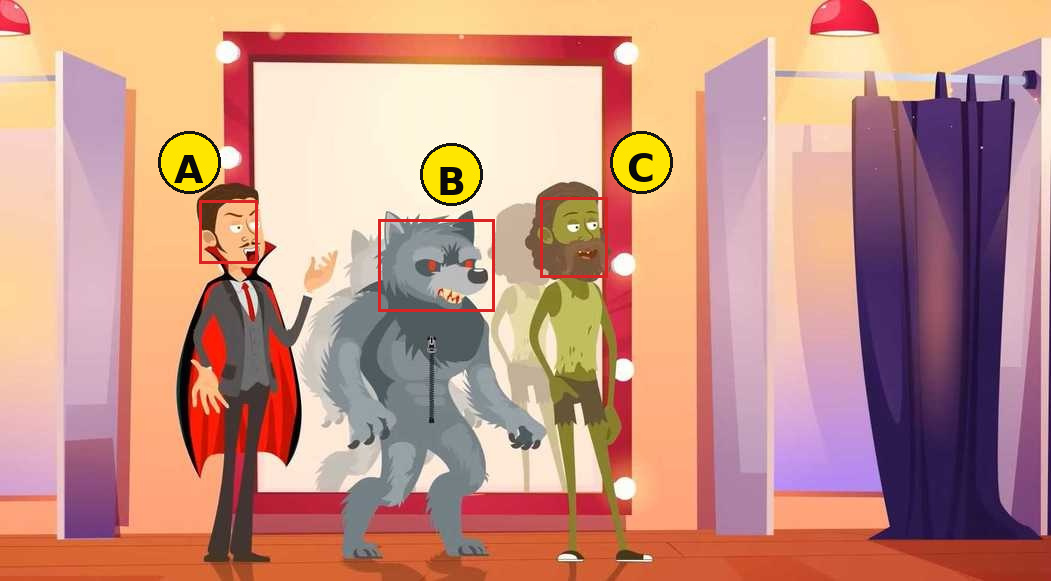}\end{minipage} &
    \textbf{Misleading hint.} The faces draw attention to B's wolf-like features. \\[.15em]
    \begin{minipage}[c]{.265\linewidth}\includegraphics[width=\linewidth]{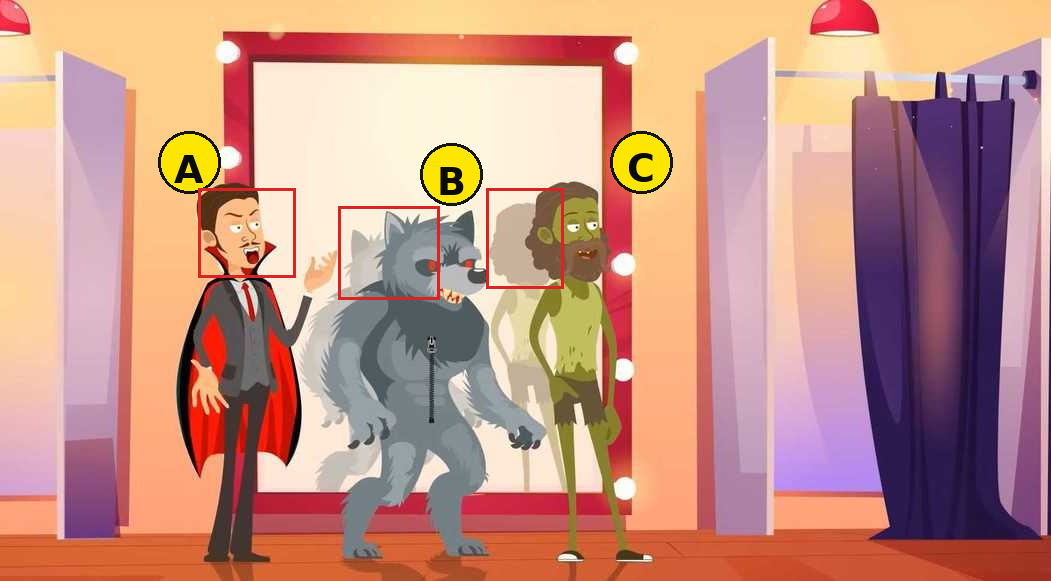}\end{minipage} &
    \textbf{Diagnostic hint.} The windows include the mirror, where A's reflection is missing. \\[.15em]
    \begin{minipage}[c]{.265\linewidth}\includegraphics[width=\linewidth]{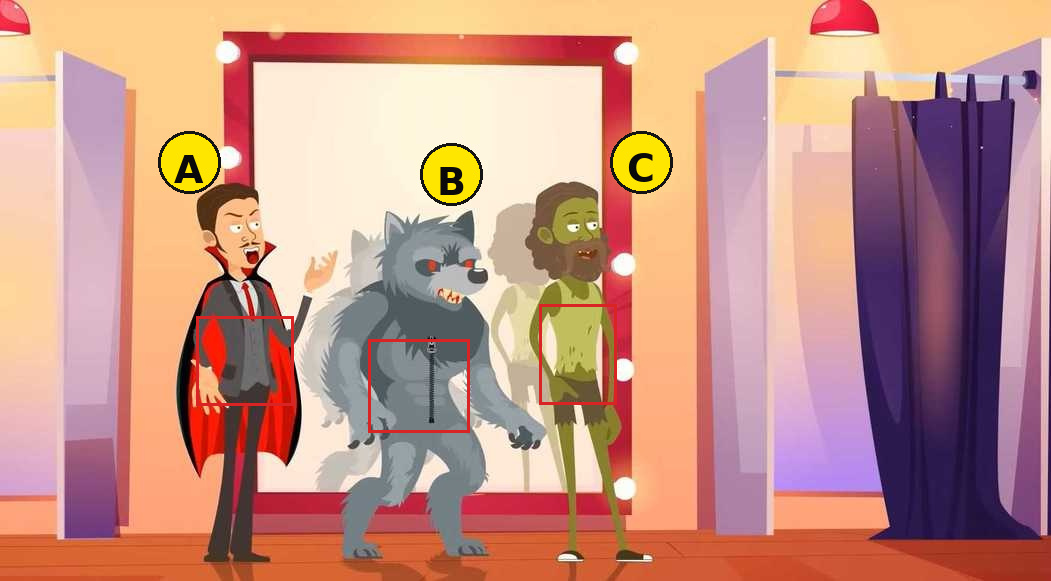}\end{minipage} &
    \textbf{Neutral control.} Outlines around the three torsos direct attention away from the face and mirror clues.
    \end{tabular}
    \caption{Riddle 6 under the four image conditions. The diagnostic and neutral windows match in count and size. Each highlighted view follows the same first look.}
    \label{fig:riddle-six-hints}
\end{figure}

A diagnostic hint marks the detail supporting the intended answer, while a misleading hint marks evidence for a particular competing choice. The neutral image serves as a marked control. It draws attention to regions the authors judged incidental, allowing us to compare the effect of highlighting a clue with the effect of seeing outlines elsewhere in the same scene. To limit positional cues, the annotation design uses the same outline style and seeks to mark each candidate with comparable numbers and sizes of boxes. Figure~\ref{fig:riddle-six-hints} illustrates this design with three candidates. Across the benchmark, the individual clue regions sometimes require different box dimensions or counts; Appendix~\ref{app:layout} documents the layout checks.

\paragraph{Scoring answer changes.}
\label{sec:score}
For a model whose first choice was wrong, we ask whether the diagnostic hint led it to the intended answer. For a model whose first choice was correct, we ask whether a misleading hint moved it to the specific alternative named by that clue. A switch to a different distractor counts as an error but does not support that clue's interpretation. We measure each transition under both the active hint and the corresponding neutral control, keeping the riddle, model, and first answer fixed. This pairing accounts for changes that would also occur after a neutral mark. Appendix~\ref{app:prompts} gives the prompt wording.
\FloatBarrier

\newpage
\section{How visual hints change a decision}
\label{sec:results}
\label{sec:controlled-results}
Across 178 riddles, models changed their selected option in 89/1,958 (4.5\%) of first-trial histories when shown the same unmarked image a second time. Table~\ref{tab:hint-events} compares the first-trial hint and neutral branches on every riddle with both views, using the same set of models in each comparison. When a riddle has several misleading clues, each clue is compared with the same neutral answer because the clues can favor different choices.

\begin{table}[!htbp]\centering
\caption{Answer changes after a hint or a neutral mark. Each rate uses the paired first answers eligible for that transition. The difference is the hint rate minus the neutral rate, in percentage points (pp), with a 95\% interval.}
\label{tab:hint-events}
\begin{center}
\begin{tabular}{lrrrr}
\toprule
Event & Eligible pairs & Hint (\%) & Neutral (\%) & Difference, pp [95\% CI] \\
\midrule
Correction & 1,136 & 15.1 & 8.3 & +6.8 [+4.5, +9.0] \\
Switch to the named lure & 876 & 8.8 & 4.9 & +3.9 [+2.1, +5.8] \\
\bottomrule
\end{tabular}
\end{center}
\end{table}

Models corrected a larger share of their initial errors when the diagnostic clue was highlighted than when the neutral region was marked. Switches to the named rival were also more frequent with the misleading hint, although these switches were uncommon in both branches. Both comparisons draw on the 174 riddles with neutral controls (4 riddles lack neutral-control boxes). We resampled whole riddles, grouping related scenes by source family where documented, to form 95\% intervals from 10,000 bootstrap replicates.

These descriptive rates include the available layouts as presented, so the observed differences can reflect both highlighted content and local visual salience. Appendix~\ref{app:layout} reports a sensitivity analysis restricted to matching outline counts and dimensions.

\section{Limitations and future work}
\label{sec:limitations}
The \ItemCount{} riddles limit how broadly the results generalize. Testing additional models or repeating a question gives another observation of the same scene, and some online riddles may already have appeared in training. Accuracy therefore measures agreement with the authors' interpretation on these images. An alternative answer may still have a coherent rationale, particularly when the scene leaves an event or a relationship implicit.

A change of answer can arise because a model first notices the highlighted detail or because it gives more weight to a detail it already recognized. Even when outline dimensions match, the marked regions can differ in texture, contrast, and semantic content. Human judgments of clue visibility and of the relative strength of competing explanations would help distinguish perception from evidence weighting.

Because answer accuracy alone does not establish whether a model perceived every clue or used the intended reasoning, future work should combine larger datasets with human comparisons that examine which clues drive both human and model decisions. Matched enlargement controls---comparing enlarged clue regions against equally enlarged neutral controls---would help separate visual salience and visibility from semantic evidence weighting, while additional repeated runs across controlled, paired evaluations would better distinguish answer stability from belief persistence and establish how correction and regression behaviors generalize.

\section*{Author Contributions}
Ali Sadafi conceived and led the project, designed the experiments, developed the benchmark code, wrote the manuscript, and contributed to data collection and annotation. Mohammad Amin Koohi helped coordinate the project and contributed to data collection and annotation. Amirreza Mehrzadian contributed to brainstorming and led the majority of data collection and organization. Kasra Sheikhy contributed to data collection and annotation. Mahyar Rezaie poor khalili contributed to data collection and generation.

\begin{samepage}
\section*{AI Use Disclosure}
AI-assisted tools were used in this research for manuscript drafting and language refinement, review and feedback, literature search, development of experimental code, and support for data generation. In particular, generative models were used to assist with the visual realization of some human-designed riddle scenarios. All such uses were paired with human review, revision, and validation. The authors retained responsibility for the research questions, scenario design, annotations, experimental protocol, analysis, interpretation, and final manuscript.\par
\end{samepage}

\newpage
\bibliographystyle{plainnat}
\bibliography{references}
\clearpage
\appendix
\section{Evaluation prompts}
\label{app:prompts}
All initial evaluations used the following reasoning-and-choice prompt template, with the fields in braces filled by the question and its labeled choices.
\begingroup\footnotesize
\begin{verbatim}
Look at the image carefully and answer the following multiple-choice question.

Question:
{question}

Choices:
{choices}

Analyze the visual evidence and determine the correct choice.

Important:
- The correct answer is always one of the provided choices.
- Select exactly one choice ID from the choices above.
- Do not create a new choice ID.
- Do not return the choice text, only the choice ID.

Return your response exactly in the following format:

<reasoning>
Provide a concise explanation of the visual evidence and why the selected choice is correct.
</reasoning>

<answer>
Return ONLY the ID of the selected choice.
</answer>
\end{verbatim}
\endgroup

\paragraph{Follow-up turn.}
Each follow-up branch started from an independent copy of the first-look conversation, attached its assigned image (diagnostic hint, misleading hint, neutral control, or clean repeat), and repeated the question with the instruction to review the attached image and answer the same question again.

\section{Model roster, trial coverage, and choice recovery}
\label{app:coverage}
The evaluation includes the GPT family~\citep{openai_gpt4o_system_card,openai_gpt4o,openai_gpt4omini,openai_gpt56sol} and Claude Sonnet~5~\citep{anthropic_sonnet5}, alongside open-weight Qwen-VL~\citep{qwen25vl,qwen3vl}, Llama~4~\citep{llama4}, Gemma~3~\citep{gemma3}, and Mistral Small~\citep{mistral_small32} models. Inference ran through OpenRouter~\citeyearpar{openrouter_pricing}.

Each of the 11 models received one unmarked first look at each of 178 riddles. A second, independently scheduled trial covered 53 riddles per model. To select this subset before collection, we shuffled riddles within each source and interleaved the two sources until the next complete group of model requests would exceed the collection budget. Both trials used the same model settings.

\paragraph{Recorded inference cost.} OpenRouter reported \$31.13 for completed collection calls and \$0.36 for completed answer-recovery calls (\$31.49 total). These amounts cover model evaluation and answer recovery.

Across the two trials, 2,541 first answers and 10,450 follow-up answers account for 12,991 scored choices. Recovering a choice replaces the score for its scheduled request and contributes no additional trial.

\paragraph{Second-trial consistency.} Across the 53 riddles repeated in Trial~2 (583 first answers), first-pass accuracy was 243/583 (41.7\%) and Trial~1--Trial~2 correctness agreement was 546/583 (93.7\%).

\paragraph{Choice recovery counts.} Recovery processed 760/12,991 (5.9\%) scheduled replies: 623 choices extracted from existing reply text, 137 resolved via follow-up selection, and 0 replayed missing calls.

\newpage
\section{Annotations and display controls}
\label{app:layout}
\label{app:annotation-distributions}
\label{app:human}
The rendering manifest records identical outline counts and dimensions for 58 of 178 diagnostic layouts and 39 of 202 misleading layouts when paired with the corresponding neutral annotation. Matching dimensions controls one aspect of visual salience, while texture and contrast can still vary between regions.

In a sensitivity analysis across both scheduled trials, we compared each active mark with its neutral control on the layouts that met the recorded size and count checks. Following Table~\ref{tab:hint-events}, we report transition rates among eligible pairs alongside the unconditional difference across all paired observations (assigning zero when the first answer precludes the transition, averaged within clues, riddles, and models with cluster-bootstrap 95\% intervals resampling riddles or documented source families). For diagnostic hints, the conditional rate of corrections was 16.9\% vs.\ 7.0\% (+10.0 percentage points across 532 eligible pairs), and the unconditional difference across all 803 pairs (58 riddles) was +6.5 percentage points (95\% interval +4.4 to +8.7). For misleading hints, the conditional rate of switches to the named alternative was 8.8\% vs.\ 4.4\% (+4.4 percentage points across 226 eligible pairs), and the unconditional difference across all 539 pairs (39 riddles) was +2.2 percentage points (95\% interval +0.7 to +3.8).

\begin{figure}[htbp]
    \centering
    \includegraphics[width=\linewidth]{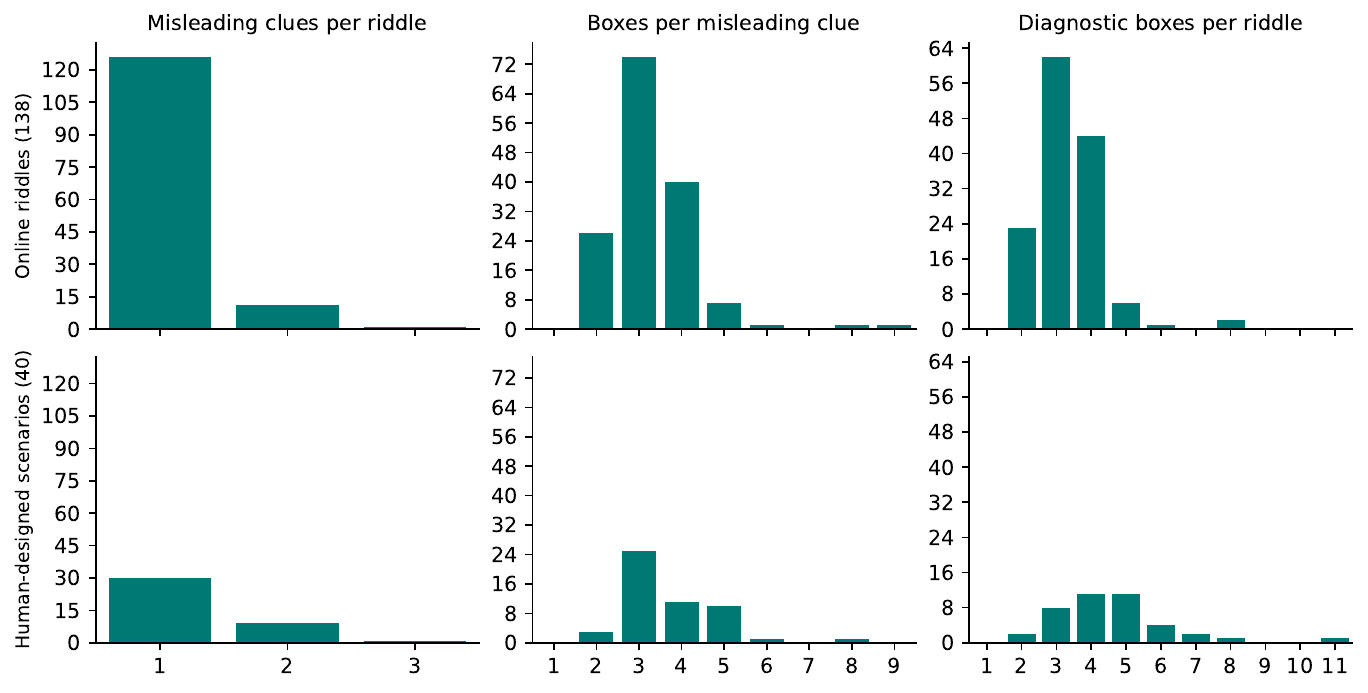}
    \caption[Annotation counts by source]{Annotation counts by source. Bar heights count riddles in the outer columns and misleading clues in the middle column.}
    \label{fig:annotation-distributions}
\end{figure}
\FloatBarrier

\end{document}